\documentclass{article}
\usepackage[eabstract]{log_2026}  

\usepackage{booktabs}
\usepackage{multirow}
\usepackage{amsfonts}
\usepackage{amsmath}
\usepackage{amsthm}
\usepackage{graphicx}
\usepackage[numbers,compress,sort]{natbib}
\usepackage{bibunits}
\PassOptionsToPackage{backref=page}{hyperref}
\usepackage{orcidlink}
\defaultbibliographystyle{unsrtnat}
\defaultbibliography{reference}

\makeatletter
\AtBeginDocument{\let\Hy@backout\@gobble}
\makeatother

\newtheorem{proposition}{Proposition}

\title{Separating Route Choice from Feasibility in Graph-Constrained Path Prediction}

\author[W. Guan et al.]{%
William Guan\,\orcidlink{0009-0003-1211-884X}\\
Princeton University\\
\email{wg6872@princeton.edu}\And
Chen Zhang\,\orcidlink{0009-0002-7537-8414}\\
Princeton University\\
\email{chen.zhang@princeton.edu}\And
J\"urgen Hackl\,\orcidlink{0000-0002-8849-5751}\thanks{Corresponding author.}\\
Princeton University\\
\email{hackl@princeton.edu}
}

\begin{document}

\maketitle

\begin{bibunit}[unsrtnat]

\begin{abstract}
Graph-constrained path predictors often mask infeasible next nodes during training and decoding.
This guarantees feasible predictions, but removes excluded nodes from softmax normalization and therefore leaves their logits without direct task supervision.
We study how this design choice separates estimation of route choice conditional on a feasible set from learning the feasible set itself.
Across three road networks and three architectures, masked and full-vocabulary objectives attain high accuracy when decoding is constrained.
Without the mask, however, masked-trained models assign their highest scores predominantly to infeasible nodes, whereas full-vocabulary models preserve substantially greater feasibility and predictive accuracy.
Graph-agnostic reference models and objective-level controls, including gradient diagnostics, structural pretraining, tied decoders, and soft masks, attribute this contrast to which logits enter the learning objective rather than to access to graph topology.
Autoregressive rollouts expose the corresponding dependence on a decoding-time constraint.
These results concern identification in the output scores, not all information encoded in hidden representations.
Feasibility must therefore remain in the objective when deployment requires meaningful scores beyond a complete and current feasible set; constrained decoding can still enforce hard validity.
\end{abstract}

\section{Introduction}

Next-node prediction on transportation networks combines a known road-network topology with trajectory observations of route-choice behavior.
Topology determines the admissible transitions, whereas trajectories characterize how travelers distribute probability among admissible successors; this factorization underlies link-based route-choice modeling \cite{Fosgerau2013Link}.
A common modeling strategy encodes topology through a hard feasibility mask that assigns $-\infty$ to every non-neighbor logit before normalization.
Related mechanisms appear in road-network prediction, molecular generation, invalid-action masking, and graph-based reasoning \cite{Wu2017Modeling,You2018Graph,Liu2018Constrained,Huang2022Closer,Das2018Go}.
Hard masking guarantees feasible predictions and reduces the normalization domain, but it also changes the probability distribution identified by the training objective.

Let $G=(V,E)$ be a directed graph with node set $V$ and edge set $E$, and let $\mathcal{N}^{+}(u)=\{v\in V:(u,v)\in E\}$ denote the out-neighbors of $u\in V$.
Let $Y$ denote the next-node random variable, let $u$ be the current node, let $x$ collect the remaining conditioning variables, and define $F=\mathbb{1}\{Y\in\mathcal{N}^{+}(u)\}$.
For any feasible next node $y\in\mathcal{N}^{+}(u)$,
\begin{equation}
\label{eq:factorization}
p(Y=y\mid x,u)=p(F=1\mid x,u)\,p(Y=y\mid x,u,F=1).
\end{equation}
A hard-masked loss estimates only the conditional choice distribution in the second factor.
Because normalization is restricted to $\mathcal{N}^{+}(u)$, excluded logits receive zero direct task gradient for that example.
By contrast, a full-vocabulary softmax assigns nonzero gradients to all competing logits and therefore provides negative evidence against non-neighbors; negative sampling approximates this mechanism in representation learning \cite{Mikolov2013Distributed}.
Shared parameters may still alter excluded scores indirectly, but the masked empirical risk does not require those scores to encode feasibility.

Evaluation with the same mask used during training cannot distinguish these learning problems.
Constrained accuracy measures how well a model ranks a supplied set of feasible candidates, but it does not characterize scores outside that set.
We therefore vary the training objective and decoding constraint independently, compare off-mask scores with graph-agnostic reference models, and evaluate the consequences in autoregressive generation.
A diagnostic that is not compared against a reference model lacking the information under investigation can support overstated conclusions about what the model has learned \cite{Hewitt2019Control,FerrariDacrema2019Progress}.
Our conclusions are restricted to output-score identification: we do not infer that masked models hold no topological information in their hidden representations, since extractability and use are distinct and a negative probe result is not evidence of absence \cite{Belinkov2022Probing}.

First, this study separates the training objective from the decoding constraint in a factorial evaluation across multiple networks and model classes.
Second, it interprets off-mask outputs using graph-agnostic reference models and controlled interventions that isolate the role of gradient support.
Third, it connects next-step identification to autoregressive trajectory generation and motivates a design principle that separates conditional-choice estimation from validity enforcement when deployment constraints may be incomplete or outdated.

\section{Experimental Design}

\paragraph{Data and task.}
We study next-node prediction on three directed road graphs paired with trajectories: a detailed Sioux Falls simulation generated with MATSim \cite{Axhausen2016MultiAgent}, and camera-derived vehicle trajectories from Jinan and Shenzhen \cite{Yu2023Cityscale}.
The graphs contain 1{,}810, 8{,}908, and 11{,}933 nodes, respectively, and the principal experiments use approximately 100{,}000 trajectories per network.
Given a recent path context, the current node, and the final observed destination, each model predicts the next node over the complete node vocabulary.
A prediction is infeasible if the selected node is not an out-neighbor of the current node.
The task estimates behavioral route choice rather than an optimal route, since observed travelers deviate systematically from shortest paths \cite{Zhu2015People}.
Duplicate and shared origin--destination trajectories are frequent (Appendix~\ref{app:audit}); absolute accuracies therefore describe the observed route population, while every objective comparison uses identical splits.

\paragraph{Models and evaluation.}
We evaluate a Transformer over the path context, a GATv2 model that performs message passing over the road-network adjacency \cite{Brody2022How}, and a second-order De~Bruijn graph neural network constructed from observed transitions \cite{Qarkaxhija2022Bruijna}, a higher-order path model of the kind shown to improve next-node prediction on road networks \cite{Zhang2025Beyond}.
All architectures receive frozen node embeddings pretrained using graph features and an adjacency-reconstruction objective, and each produces scores over the complete node vocabulary.
Masked training restricts cross-entropy normalization to $\mathcal{N}^{+}(u)$, whereas full-vocabulary training applies standard cross-entropy over all nodes.
Each trained model is evaluated with both constrained and unconstrained decoding.
We report accuracy under both decoding modes, top-1 infeasibility under unconstrained decoding, and adjacency AUC, defined as the probability that a neighbor receives a higher logit than a non-neighbor.
Preprocessing, implementation details, reference models, and additional controls appear in the appendix.

\section{Results}

\subsection{Masked training identifies conditional choice but not off-mask feasibility}

Table~\ref{tab:matrix} reports the complete factorial comparison of training and decoding conditions.
Under constrained decoding, both objectives yield high accuracy, with masked training exceeding full-vocabulary training by 1.8--7.4 percentage points, consistent with direct optimization of the conditional distribution over the feasible successors used at evaluation.
Under unconstrained decoding, masked-trained accuracy decreases to 0.003--0.032, and 97.0--99.7\% of top-1 predictions are infeasible.
Full-vocabulary models retain substantially higher accuracy and reduce infeasibility to 3.7--39.2\%.
The same qualitative pattern holds within each model class: a sequence model, a graph message-passing architecture, and a higher-order path model.
The Sioux Falls block is replicated over five seeds that jointly re-randomize initialization, the 80/20 split, and the evaluation windows (Appendix~\ref{app:audit}): no standard deviation exceeds $0.011$, five-seed mean infeasibility is 99.2--99.7\% under masked and 3.1--7.3\% under full-vocabulary training, and the unconstrained-accuracy gap between the objectives exceeds $0.77$ in every run.
The Jinan and Shenzhen rows, the rollouts, the closure tests, and the diagnostic experiments use a single seed.

\begin{table}[t]
\centering
\caption{Training objective $\times$ decoding constraint across networks and architectures. Infeasibility is measured under unconstrained decoding.
All table entries are seeded. Block replicates over five seeds with all standard deviations at most $0.011$ (Appendix~\ref{app:audit}).}
\label{tab:matrix}
\footnotesize
\setlength{\tabcolsep}{3pt}
\begin{tabular}{llrrrrrr}
\toprule
& & \multicolumn{2}{c}{Constrained accuracy} & \multicolumn{2}{c}{Unconstrained accuracy} & \multicolumn{2}{c}{Infeasible (\%)} \\
\cmidrule(lr){3-4}\cmidrule(lr){5-6}\cmidrule(lr){7-8}
Network & Architecture & Masked & Full-vocabulary & Masked & Full-vocabulary & Masked & Full-vocabulary \\
\midrule
Sioux Falls & Transformer & 0.929 & 0.897 & 0.003 & 0.873 & 99.7 & 3.7 \\
            & GAT         & 0.929 & 0.867 & 0.003 & 0.801 & 99.7 & 7.8 \\
            & DBGNN       & 0.915 & 0.841 & 0.004 & 0.783 & 99.4 & 7.2 \\
\midrule
Jinan       & Transformer & 0.917 & 0.878 & 0.009 & 0.759 & 99.3 & 17.0 \\
            & GAT         & 0.863 & 0.800 & 0.012 & 0.534 & 98.8 & 39.2 \\
            & DBGNN       & 0.863 & 0.797 & 0.012 & 0.608 & 98.8 & 27.8 \\
\midrule
Shenzhen    & Transformer & 0.930 & 0.912 & 0.031 & 0.886 & 97.0 & 3.7 \\
            & GAT         & 0.921 & 0.867 & 0.020 & 0.819 & 97.8 & 6.7 \\
            & DBGNN       & 0.918 & 0.860 & 0.032 & 0.780 & 97.0 & 9.6 \\
\bottomrule
\end{tabular}
\end{table}

The reduced infeasibility of full-vocabulary models should not be interpreted as recovery of the complete road network.
The learned relation primarily reflects the transition support represented in the trajectory observations, while edges absent from training receive little behavioral supervision.
The result therefore concerns output-space feasibility discrimination, not complete topological reconstruction.

\subsection{Graph-agnostic reference models are necessary for interpreting structural probes}

Removing the mask evaluates logits outside the candidate set used during masked training, but the resulting metrics may also reflect non-topological signals.
Reference models without access to the graph are therefore necessary to determine whether a structural metric is sensitive to topology rather than to correlated inputs or marginal statistics \cite{Poliak2018Hypothesis,Gururangan2018Artifacts}.
On detailed Sioux Falls, a uniform predictor is infeasible on 99.87\% of evaluation steps, compared with 98.87\% for the masked Transformer.
A destination-copy predictor, which uses the supplied destination but has no access to adjacency or path context, is infeasible on 79.81\% of steps.
Similarly, a predictor that ranks nodes only by their target frequency in the training split achieves adjacency AUC 0.812 (0.816 within-instance; Appendix~\ref{app:nulls}) without access to the graph, whereas the masked Transformer and its tied-decoder variant achieve 0.392 and 0.465.
The same ordering holds on the real-world data: the frequency reference reaches adjacency AUC 0.801 on Jinan and 0.948 on Shenzhen, the masked Transformers 0.341 and 0.382, and the full-vocabulary models 0.923 and 0.965, so on Shenzhen the full-vocabulary margin over a graph-blind reference is only 0.017 (Appendix~\ref{app:nulls}).
These comparisons do not indicate poor conditional performance (under constrained decoding the masked Transformer reaches 0.928 and substantially exceeds the references) but show that unconstrained infeasibility and pooled adjacency AUC are insufficient, in isolation, to establish that topological information was learned.

\begin{table}[t]
\centering
\caption{Graph-agnostic reference models and trained Transformer models on detailed Sioux Falls.
Reference values are exact expectations over the evaluation-window draw; trained-model rows use seed 42.}
\label{tab:nulls}
\footnotesize
\setlength{\tabcolsep}{4pt}
\begin{tabular}{lrrrr}
\toprule
Predictor & Infeasible (\%) & \shortstack{Unconstrained\\accuracy} & \shortstack{Adjacency\\AUC} & \shortstack{Constrained\\accuracy} \\
\midrule
Uniform random & 99.87 & 0.001 & 0.500 & -- \\
Destination copy & 79.81 & 0.199 & -- & 0.199 \\
Frequency scorer & 98.88 & -- & 0.812 & -- \\
\midrule
Masked training & 98.87 & 0.011 & 0.392 & 0.928 \\
Full-vocabulary training & 4.37 & 0.860 & 0.983 & 0.891 \\
Walk pretraining only & 18.04 & 0.396 & 0.995 & 0.484 \\
\bottomrule
\end{tabular}
\end{table}

\subsection{Objective support governs off-mask discrimination}

The analytical gradient and control experiments attribute the separation to the logits included in the objective rather than to optimization failure or insufficient access to graph structure.
For a masked example, every logit outside $\mathcal{N}^{+}(u)$ receives exactly zero direct task gradient.
For a full-vocabulary example, all competing nodes participate in the normalization and receive gradient.
Consistent with this distinction, adjacency AUC on detailed Sioux Falls reaches 0.983 after full-vocabulary training but remains below chance after masked training.

The result persists when the architecture performs message passing over the road-network adjacency and when the Jinan trajectory budget is increased eightfold.
Structural pretraining on random walks over the road graph yields adjacency AUC 0.995 but only 0.484 constrained route-choice accuracy, demonstrating that the two capabilities are dissociable and that neither implies the other.
A distance-bias parameterization confirms that non-neighbor distance buckets receive no task gradient under masked training, whereas all buckets are updated under full-vocabulary training.
A tied decoder removes independent node-specific output parameters and forces all scores to depend on frozen structural embeddings, yet masked training still produces substantially lower adjacency AUC than full-vocabulary training.
Finally, a soft-mask sweep shows adjacency discrimination falling monotonically as the penalty on non-neighbors increases, while constrained-decoding accuracy remains nearly invariant.

\subsection{Autoregressive generation quantifies dependence on constrained decoding}

Autoregressive generation converts next-step score miscalibration into trajectory-level failure as predictions move the model beyond the states represented in its training distribution \cite{Bengio2015Scheduled,Ranzato2016Sequence,Ross2011Reduction}.
On 984 detailed Sioux Falls rollouts, the masked-trained Transformer achieves route-overlap F1 0.68 and 70.7\% valid arrivals under constrained decoding, but only F1 0.002 and 0.1\% valid arrivals when the mask is removed.
The full-vocabulary model is less sensitive: F1 changes from 0.59 to 0.54, valid arrivals from 56.6\% to 47.7\%, and 52\% of unconstrained trajectories remain feasible throughout.
The same ordering is observed on Jinan and Shenzhen.
These results quantify the masked-trained model's dependence on an externally supplied decoding constraint.

\section{Discussion and Conclusion}
\label{sec:discussion}

Hard feasibility masking changes the statistical estimand from an unconditional next-node distribution to a route-choice distribution conditional on a supplied feasible set; accuracy under the same constraint therefore measures conditional route choice, not feasibility discrimination across the complete output space.
Graph-agnostic reference models further show that off-mask metrics can reflect destination proximity or marginal node frequency rather than adjacency information, an instance of a metric satisfied through an unintended mechanism \cite{Geirhos2020Shortcut,Lapuschkin2019CleverHans}.
The zero-gradient identity and mask-removal evaluation were established for invalid-action masking, where masked-trained agents retained partially useful off-mask behavior \cite{Huang2022Closer}; the present study extends the analysis to graph-constrained path prediction through reference models, objective-level controls, and trajectory-level evaluation.

For model evaluation, constrained accuracy and off-mask structural discrimination therefore address different estimands and should be reported separately.
Structural probes additionally require reference models controlling for non-topological predictors correlated with the road graph.
Accordingly, evaluation should distinguish constrained accuracy, unconstrained feasibility, adjacency discrimination, and generalization to unobserved edges, stating the candidate set over which each ranking metric is computed \cite{Hu2020OGB}.

The findings support separating the learning objective from the decoding constraint: when deployment consistently provides an accurate feasibility mask, masked training is a coherent and often more accurate estimator of conditional route choice.
When scores must remain meaningful because the constraint may be unavailable, incomplete, or outdated (the single-edge closure of Appendix~\ref{app:rollouts} being one minimal measured instance), the training objective must retain a feasibility-learning signal.
Full-vocabulary cross-entropy provides one such signal; a hybrid objective combining a masked conditional-choice loss with explicit feasibility prediction provides another, related to concurrent work that jointly trains a policy and feasibility classifier to remove dependence on an oracle mask \cite{Zabounidis2026Overcoming}.
The soft-mask sweep of Appendix~\ref{app:softmask} evaluates a one-parameter family of such hybrids on the controlled 24-node variant, and the distance-prior parameterization of Appendix~\ref{app:bias} composes a structural prior with masked training at no constrained-accuracy cost; a hybrid with a trained feasibility head is left for future work; under any objective, constrained decoding can still enforce hard validity at inference.

Three qualifications apply: unconstrained-logit evaluation characterizes information identified in output scores, not the full content of hidden representations; the learned feasibility relation reflects transitions represented in the trajectory data, not recovery of all road-network edges; and the experiments concern transportation networks, though the gradient mechanism applies to any masked softmax objective.
Within this scope, hard feasibility masking identifies conditional choice among supplied successors, whereas objectives retaining non-neighbors in the normalization additionally identify output-space feasibility.

\section*{Acknowledgements}
This material is based upon work supported by the U.S. Department of Energy, Office of Science, Office of Biological and Environmental Research, as part of the Genesis Mission National Science and Technology Challenges under Award Number DE-SC-0026575. 
Furthermore, this work was supported by a grant from the Fund for Energy Research with Corporate Partners, administered by the Andlinger Center for Energy and the Environment at Princeton University.

\section*{Author Contributions}
W.G.: methodology, programming, and investigation.
C.Z.: conceptualization, data curation, and validation.
J.H.: conceptualization, supervision, and funding acquisition.
All authors contributed to writing, reviewing, and editing the manuscript.

\putbib[reference]
\end{bibunit}

\clearpage
\appendix
\renewcommand{\refname}{Appendix References}
\begin{bibunit}[unsrtnat]

\section{Formal Identification Statement}

The direct gradient statement underlying the analysis has been established for invalid-action masking in reinforcement learning \cite{Huang2022Closer}.
Here we state the corresponding supervised result to delimit the scope of the empirical claim.

\begin{proposition}[Off-mask non-identification]
\label{prop:ident}
Let $z_i\in\mathbb{R}^{\lvert V\rvert}$ denote the logits for example $i$, with current node $u_i$ and feasible target $y_i\in\mathcal{N}^{+}(u_i)$, and define
\begin{equation}
\ell_i^{\mathrm{mask}}=-z_{i,y_i}+\log\sum_{v\in\mathcal{N}^{+}(u_i)}e^{z_{i,v}}.
\end{equation}
Then $\partial\ell_i^{\mathrm{mask}}/\partial z_{i,v}=0$ for every $v\notin\mathcal{N}^{+}(u_i)$.
If the model class permits variation of off-mask coordinates while holding all in-mask coordinates fixed, the masked empirical risk does not identify the off-mask coordinates.
\end{proposition}

The qualification on the model class is important because shared parameters may modify off-mask logits indirectly.
The tied-decoder experiment in Appendix~\ref{app:tied} removes independent node-specific output parameters and evaluates whether shared structural geometry is sufficient to recover adjacency discrimination under masked training.
The result remains negative, indicating that the empirical effect extends beyond the coordinate-wise statement of Proposition~\ref{prop:ident}.

\section{Data and Preprocessing}
\label{app:data}

\subsection{Datasets}

Table~\ref{tab:datasets} summarizes the three road networks and associated trajectory collections.
The road graph is the Sioux Falls benchmark network \cite{LeBlanc1975Efficient,TNTP2026Transportation}, in the detailed variant whose node coordinates are given in projected metric units.
The trajectories are generated with MATSim from a synthetic demand of 54{,}546 agents with daily activity schedules, congestion dynamics, and co-evolutionary route adaptation \cite{Axhausen2016MultiAgent}.
Higher-order path analysis has been used to quantify how representative this benchmark is of empirical mobility \cite{Zhang2025Rethinking}.
The Jinan and Shenzhen trajectories are reconstructed from city-scale traffic-camera networks by re-identifying vehicles across more than 3{,}000 cameras \cite{Yu2022SpatioTemporal,Yu2023Cityscale}.
Trips are bounded by the first and last camera observations, and segments between consecutive cameras are matched to the road graph by the recovery framework of the source dataset, following the standard hidden-Markov formulation of map matching \cite{Newson2009Hidden}; the destination therefore denotes the final observed node rather than necessarily the physical endpoint of the trip.
The Shenzhen trajectories primarily cover the Bao'an District, while node embeddings and prediction scores are defined over the complete municipal graph.

\begin{table}[h]
\centering
\caption{Datasets after edge-consistency filtering.
Edge coverage is the fraction of road-network edges traversed at least once.
The within-district edge coverage for Shenzhen is 63.2\%.}
\label{tab:datasets}
\small
\begin{tabular}{lrrrlr}
\toprule
Network & Nodes & Edges & Trajectories & Source & Edge coverage \\
\midrule
Sioux Falls & 1{,}810 & 3{,}359 & 105{,}101 & simulation & 88.7\% \\
Jinan & 8{,}908 & 23{,}312 & 1{,}061{,}298 & cameras & 52.1\% \\
Shenzhen & 11{,}933 & 27{,}410 & 496{,}026 & cameras & 8.0\% \\
\bottomrule
\end{tabular}
\end{table}

Trajectories containing a consecutive node pair that is not an edge are removed before training.
This filtering retains 1{,}061{,}298 of 1{,}073{,}319 Jinan trajectories and 496{,}026 of 513{,}921 Shenzhen trajectories.
The principal real-world experiments uniformly subsample 100{,}000 trajectories using a fixed random generator.
A second filter retains only trajectories long enough to supply a complete context window and a target.
This reduces the 105{,}101 detailed Sioux Falls trajectories to 95{,}447 and the 24-node variant from 90{,}785 to 26{,}820; all reported instance counts refer to these post-filter sets.
Within any given experiment, masked and full-vocabulary objectives use the same 80/20 trajectory split, so the two objectives are compared on identical data.
The follow-up experiments in Appendices~\ref{app:nulls}--\ref{app:rollouts} use an explicitly seeded split generator, whereas the main grid inherits the ambient generator state.
These analyses therefore use different partitions, and comparisons between objectives are made within each experiment rather than across experiments.

\subsection{Prediction examples}

Each path is represented as a node sequence $p=(v_1,\ldots,v_L)$ satisfying $(v_i,v_{i+1})\in E$.
An instance contains a context of seven consecutive nodes, the current node, the next-node target, and the final node of the complete observed trajectory as the destination.
The predictor therefore conditions on recent movement, current position, and the observed endpoint.
All target transitions are feasible by construction.
The context window is drawn uniformly at random from the eligible positions of the trajectory at the moment the instance is accessed, rather than fixed once per trajectory.
The context window is therefore resampled in every training epoch and evaluation pass, and each reported model metric corresponds to one realization of this sampling process.
The reference models in Appendix~\ref{app:nulls} are instead computed as exact expectations over the same process.
The five-seed replication of Appendix~\ref{app:audit} redraws the evaluation windows independently in every run, so the reported grid standard deviations integrate seed, split, and window-sampling variability jointly; across the final ten evaluation passes of the five masked-trained Transformer runs, the pass-to-pass standard deviation of constrained accuracy is 0.001--0.003, an upper bound on window-sampling noise comparable to the binomial standard error of 0.0018 at $n{=}19{,}089$.
The controlled 24-node network of Appendix~\ref{app:softmask} uses a context length of three, because its trajectories are too short to admit seven.

\subsection{Node and edge features}

Each node is represented by six attributes: two planar coordinates, standardized to zero mean and unit variance, and four unstandardized structural quantities, namely betweenness centrality \cite{Freeman1977Set}, closeness centrality \cite{Sabidussi1966Centrality,Freeman1978Centrality}, PageRank at damping factor $0.85$ \cite{Gleich2015PageRank}, and the stationary distribution of the random walk at damping factor $0.95$ \cite{Masuda2017Random}.
The last two therefore differ only in damping and are not independent quantities.
The coordinates are the projected planar coordinates supplied with each network rather than geographic latitude and longitude.
Centralities are computed exactly on Sioux Falls.
On the two networks with more than 3{,}000 nodes, they are estimated by sampling: betweenness uses 1{,}000 pivots \cite{Brandes2001Faster,Brandes2007Centrality}, and closeness uses breadth-first searches rooted at 1{,}000 sources of the undirected graph \cite{Eppstein2004Fast}, normalized over reached sources.
All computations use NetworkX \cite{Hagberg2008Exploring}.
Road edges retain length, free-flow speed, capacity, and number of lanes for the simulated network; the camera-derived networks supply length and a factorized road-class label.
A GATv2 autoencoder \cite{Brody2022How,Velickovic2018Graph} maps the node attributes to 16-dimensional frozen embeddings.
Its objective combines feature reconstruction, cosine separation of adjacent and sampled non-adjacent node pairs, and a penalty on the reciprocal of the per-dimension embedding variance.
The variance term discourages representation collapse, analogous to variance regularization in self-supervised learning, but uses a scale-free rather than hinged formulation \cite{Bardes2022VICReg}.
For node embeddings $Z$, the objective is
\begin{equation}
\mathcal{L}_{\mathrm{AE}}=\mathcal{L}_{\mathrm{feature}}-\lambda\mathcal{L}_{\mathrm{structure}}+\gamma\mathcal{L}_{\mathrm{variance}},
\end{equation}
with $\lambda=0.25$ and $\gamma=0.01$.
The adjacency-reconstruction term uses all observed edges and an equal number of sampled non-adjacent pairs, following the general reconstruction design of \citet{Salehi2019Graph} and the reconstruction objective of graph autoencoders \cite{Kipf2016Variational}.
The autoencoder is trained for 300 epochs with AdamW at learning rate $3\times10^{-4}$, after which the embeddings are frozen.

\section{Prediction Architectures and Training}
\label{app:models}

\paragraph{Transformer}
The Transformer receives the seven context embeddings with fixed sinusoidal positional encodings \cite{Vaswani2017Attention}.
A one-layer, four-head encoder processes the context, and the representation at its final position serves as the sequence summary.
This summary is concatenated with the current-node and destination embeddings and projected to $|V|$ logits by a single linear layer.

\paragraph{GAT}
The GAT initializes the road graph with the frozen node embeddings and edge attributes, then applies GATv2 message passing over the road-network adjacency \cite{Velickovic2018Graph,Brody2022How}, in the general message-passing form of \citet{Gilmer2017Neural}.
The predictor stacks two GATv2 layers with four attention heads, dropout 0.2, ReLU activations, input dimension 16 (the frozen embeddings of Appendix~\ref{app:data}), hidden dimension 32, and output dimension 16, incorporates the edge attributes of Appendix~\ref{app:data} through the attention mechanism, and applies no residual connections, jumping knowledge, or normalization.
The readout is a single linear map from the concatenated current-node and destination representations to $|V|$ logits, trained under the shared optimization settings below.
This architecture receives the road-network topology directly but does not encode ordered path context.
Because every objective comparison is made within a fixed architecture, the absent path context lowers the GAT's absolute accuracy but cannot account for the masked-versus-full-vocabulary contrast, which appears within the GAT itself and in both context-bearing architectures; a context-matched GAT variant would additionally permit absolute cross-architecture comparison and is left for future work.

\paragraph{De~Bruijn GNN}
The second-order De~Bruijn graph is constructed from transitions observed in the training trajectories \cite{Qarkaxhija2022Bruijna}.
Higher-order representations of this kind capture non-Markovian structure in empirical pathway data \cite{Rosvall2014Memory,Zhang2025Beyond}.
Although principled procedures exist for selecting the order \cite{Scholtes2017Network}, and a third-order model has been reported to balance accuracy and complexity on Sioux Falls trajectory data \cite{Zhang2025Beyond}, we fix it at two throughout rather than selecting it separately for each network.
Order selection tunes the absolute accuracy of the higher-order model; the reported quantity is the contrast between training objectives within the fixed order-two architecture, a contrast that appears on all three networks (Table~\ref{tab:matrix}). A thinner effective receptive field on the larger graphs is shared by both objectives and cannot by itself produce the masked model's off-mask collapse.
Each second-order state concatenates the embeddings of its two constituent first-order nodes.
Nodes not observed during training are represented by sentinel zero vectors to prevent test-set leakage.
The updated current-state and destination representations are projected to the complete node vocabulary.

\paragraph{Optimization}
Each architecture is trained for 50 epochs under masked and full-vocabulary objectives, using batch size 32, context length seven, and AdamW \cite{Loshchilov2019Decoupled,Kingma2015Adam} with learning rate $10^{-3}$.
Masked training assigns $-\infty$ to non-neighbor logits before the softmax, whereas full-vocabulary training applies ordinary cross-entropy over all nodes.
Unless otherwise stated, initialization and subsampling use seed 42, with the splitting caveat noted in Appendix~\ref{app:data}.
All models are implemented in PyTorch and PyTorch Geometric \cite{Paszke2019PyTorch,Fey2019Fast}.

\section{Metrics and Graph-Agnostic Reference Models}
\label{app:nulls}

\paragraph{Next-step metrics}
Constrained accuracy selects the maximum-scoring current out-neighbor.
Unconstrained accuracy selects the maximum-scoring node over the complete vocabulary.
Top-$k$ infeasibility is the fraction of the $k$ highest-scoring nodes that are not out-neighbors.
Adjacency AUC is the probability that the logit of a randomly selected neighbor exceeds that of a randomly selected non-neighbor, equivalent to the Mann--Whitney ranking statistic \cite{Hanley1982Meaning}.
The implementation pools scores across evaluation instances rather than averaging instance-level AUC values.
Pooling matters: the candidate set over which a ranking metric is computed materially changes its value, and pooled estimates are known to differ systematically from estimates restricted to a per-instance candidate set \cite{Yang2015Evaluating,Hu2020OGB}.
We adopt the pooled form because it is what the implementation computes, and report it as such.
For the frequency reference of this appendix, both forms were computed exactly: pooled adjacency AUC $0.8123\pm0.0001$ and within-instance AUC $0.8162\pm0.0001$ over five splits ($0.596$ versus $0.599$ on the 24-node variant), so this confound persists essentially unchanged under a per-instance candidate set.
The two estimators also agree for the trained Sioux Falls Transformers: the masked model attains within-instance AUC 0.413 (0.392 pooled) and the full-vocabulary model 0.988 (0.983 pooled), so the contrast between objectives is insensitive to the choice of estimator.
The main text reports top-1 infeasibility and adjacency AUC.

\paragraph{Reference predictors}
The uniform reference predictor samples one node uniformly from the vocabulary, with expected infeasibility $1-|\mathcal{N}^{+}(u)|/|V|$ for current node $u$.
The destination-copy predictor outputs the destination supplied as an input and has no access to the adjacency relation or path context.
The frequency predictor assigns each node a score equal to its target frequency in the training split and has no access to the graph.
Reference values are exact expectations over the random evaluation-window draw and were recomputed over five split realizations, with standard deviation at most 0.003.
The same references computed on the camera-derived networks show the same structure: the frequency scorer attains pooled adjacency AUC 0.801 on Jinan (0.811 within-instance) and 0.948 on Shenzhen (0.950), with top-1 infeasibility 99.6\% and 97.9\%, uniform-reference infeasibility 99.97\% and 99.98\%, and destination-copy accuracy 0.280 and 0.179 (split-level standard deviations below 0.003).
A scorer with no access to the graph therefore reaches adjacency AUC 0.95 on Shenzhen, which quantifies how much of a pooled adjacency score marginal statistics alone can explain on these networks.
The trained Transformers reproduce the contrast on both camera networks (evaluation of the seed-42 checkpoints of Appendix~\ref{app:rollouts}): masked training attains adjacency AUC 0.341 pooled (0.368 within-instance) on Jinan and 0.382 (0.416) on Shenzhen, below chance and far below the graph-blind references, whereas full-vocabulary training attains 0.923 (0.934) and 0.965 (0.966), above the corresponding reference floors of 0.801 and 0.948.
The destination-copy predictor exploits the occurrence of evaluation windows near the end of a trajectory, while the frequency predictor captures confounding between node visitation frequency, degree, and pooled adjacency AUC.
These reference models demonstrate that the structural probes are influenced by non-topological signals.
More generally, a baseline that lacks the information nominally required by a task reveals how much of a reported score is attributable to that information \cite{Poliak2018Hypothesis,Hewitt2019Control}.

\section{Additional Objective-Level Controls}

The data-scaling control below uses Jinan, and the graph-agnostic reference models of Appendix~\ref{app:nulls} are computed on all three networks.
The remaining diagnostics of this appendix are run on detailed Sioux Falls, where exhaustive enumeration of all 1{,}810 candidate nodes is tractable for every metric; only the soft-mask sweep of Appendix~\ref{app:softmask} and its accompanying reference values use the controlled 24-node variant.
These diagnostics localize the cause of a phenomenon that Table~\ref{tab:matrix} shows on every network and architecture and that the rollout and closure experiments of Appendix~\ref{app:rollouts} reproduce at the trajectory level on every network.

\subsection{Data scaling and graph-aware architectures}

For the Jinan Transformer, increasing the trajectory budget from 100{,}000 to 800{,}000 reduces full-vocabulary top-1 infeasibility from 17.0\% to 11.9\%, a smooth improvement of the kind data scaling generally produces \cite{Rosenfeld2020Constructive}.
Masked training remains at 99.2--99.3\% over the same range, so the additional data is not the binding constraint.
The GAT performs message passing over the road-network adjacency in every forward pass, yet masked-trained infeasibility remains 97.8--99.7\% across networks.
The De~Bruijn GNN, whose computational graph represents observed second-order transitions, exhibits the same qualitative behavior under masking.

Oversmoothing and oversquashing \cite{Li2018Deeper,Oono2020Graph,Alon2021Bottleneck} are unlikely alternative explanations for the off-mask collapse.
The GAT predictor has two message-passing layers, below the depths at which oversmoothing is typically observed, and an architecture-level pathology would afflict both training objectives equally, whereas the identical GAT reduces infeasibility to 6.7--39.2\% under full-vocabulary training.
The collapse also occurs in the Transformer, which performs no message passing, and the soft-mask sweep of Appendix~\ref{app:softmask} reproduces it continuously within a single fixed architecture by varying only the objective, consistent with the gradient-support mechanism of Proposition~\ref{prop:ident}.

\subsection{Tied structural decoder}
\label{app:tied}

The standard output layer contains one trainable row per node, so Proposition~\ref{prop:ident} applies directly to output rows that are excluded from a masked candidate set.
The tied decoder removes these independent output parameters, following the principle of tying input and output embeddings in language models \cite{Press2017Output,Inan2017Tying}.
Here, however, the tied matrix is frozen rather than only shared.
It replaces the learned output matrix with the frozen structural embeddings $Z\in\mathbb{R}^{\lvert V\rvert\times d}$ and assigns node scores $s(qZ^{\top})$, where $q$ is a learned query and $s$ is a scalar temperature initialized at 4.0.
Every parameter update therefore modifies all node logits through the shared embedding geometry.
Masked training nevertheless attains constrained accuracy 0.844, unconstrained accuracy 0.0004, top-1 infeasibility 99.96\%, and adjacency AUC 0.465.
Full-vocabulary training with the same decoder attains adjacency AUC 0.868 and unseen-edge AUC 0.848, although its absolute next-step performance is lower than that of the unconstrained output layer.
Adding a node-specific bias improves absolute performance and provides a direct measure of objective coverage: the 120 nodes that never occur in a masked candidate set retain exactly zero bias, whereas under full-vocabulary training the corresponding biases attain magnitudes as large as 20.3.

\subsection{Distance-bias gradient test}
\label{app:bias}

A learnable scalar bias $\phi(b(d_G(u,v)))$ is added to every output logit, where $d_G(u,v)$ is the directed shortest-path hop distance from $u$ to $v$.
The bucket function $b:\mathbb{N}_0\cup\{\infty\}\to\{0,\ldots,8\}$ maps distance $0$ (self) to bucket $0$, distances $1$ through $5$ to buckets $1$ through $5$, distances $6$--$10$ to bucket $6$, distances $11$--$20$ to bucket $7$, and distances greater than $20$ or unreachable pairs to bucket $8$; $\phi:\{0,\ldots,8\}\to\mathbb{R}$ has one learnable parameter per bucket.
With zero initialization and masked training, only the neighbor category changes over the 119{,}350 optimization steps of the run; every non-neighbor category remains exactly zero to floating-point precision.
With a distance-based prior and masked training, every non-neighbor parameter is rescaled by a single common factor, preserving the relative proportions of the prior.
Under this prior, masked training attains adjacency AUC 0.890, versus 0.365 under zero initialization, at unchanged constrained accuracy 0.928; top-1 infeasibility remains 95.6\% and unseen-edge AUC is 0.231, so the recovered discrimination measures the contribution of structure supplied outside the loss under masked training, not what masked training learns.
This pattern is consistent with decoupled weight decay \cite{Loshchilov2019Decoupled} acting on parameters that receive no task gradient.
With full-vocabulary training, every distance category receives task gradient, the parameter vector changes by $\ell_2=26.3$, top-1 infeasibility reaches 0.0\%, and adjacency AUC reaches 0.99996.
Its unseen-edge AUC reaches 0.997, an upper bound set largely by the parameterization itself, whose bucket structure has direct access to hop distance.
Under the standard output head, full-vocabulary training attains unseen-edge AUC 0.567, and under the structure-sharing tied decoder of Appendix~\ref{app:tied} it attains 0.848: edges never traversed in training, for which no transition-frequency signal exists, are ranked above non-edges when structure is shared across output rows, while the standard head's discrimination is largely explained by frequency-correlated signal.
This experiment separates the absence of task gradient from ordinary parameter decay.

\subsection{Structural pretraining}

To quantify output-space adjacency discrimination attainable without behavioral data, the Transformer is pretrained for 20 epochs on 100{,}000 uniform random walks over the complete Sioux Falls graph.
The walks form a training corpus analogous to random-walk graph representation learning \cite{Perozzi2014DeepWalk}.
The pretrained model attains adjacency AUC 0.995, unseen-edge AUC 0.997, and top-1 infeasibility 18.0\%, but only 0.484 constrained route-choice accuracy.
The same architecture trained on trajectories under the masked objective inverts this profile, reaching 0.928 constrained accuracy at adjacency AUC 0.392.
Adjacency discrimination and conditional route-choice accuracy are therefore dissociable, and neither is evidence for the other.
Continuing full-vocabulary training of the pretrained model on trajectories yields top-1 infeasibility 3.8\% and unseen-edge AUC 0.576, close to the value of 0.567 obtained by full-vocabulary training from random initialization.
The advantage conferred by pretraining on edges absent from the behavioral data therefore does not survive the downstream objective.

\subsection{Soft-mask sweep}
\label{app:softmask}

During training only, a finite penalty $M$ is subtracted from every non-neighbor logit.
The settings $M\in\{0,1,2,5,10,\infty\}$ interpolate between full-vocabulary training and hard masking.
On a controlled 24-node Sioux Falls variant, adjacency discrimination decreases monotonically as the penalty attenuates the softmax probability and gradient assigned to non-neighbors.

\begin{table}[h]
\centering
\caption{Soft-mask sweep on the controlled 24-node network.
$M$ is the penalty subtracted from every non-neighbor logit during training.}
\label{tab:softmask}
\small
\begin{tabular}{lrrrrrr}
\toprule
Penalty $M$ & 0 & 1 & 2 & 5 & 10 & $\infty$ \\
\midrule
Adjacency AUC & 0.960 & 0.949 & 0.929 & 0.827 & 0.699 & 0.652 \\
Top-1 infeasible (\%) & 0.2 & 0.6 & 0.9 & 4.8 & 21.4 & 30.4 \\
Constrained accuracy & 0.974 & 0.974 & 0.974 & 0.974 & 0.976 & 0.975 \\
Unconstrained accuracy & 0.972 & 0.970 & 0.968 & 0.937 & 0.779 & 0.690 \\
\bottomrule
\end{tabular}
\end{table}

Each finite $M>0$ is a hybrid objective (a conditional-choice loss plus a soft feasibility penalty on non-neighbor logits), so the sweep spans a one-parameter family of such objectives between the two endpoints.
Constrained accuracy is nearly invariant across the sweep, even as adjacency AUC and unconstrained performance deteriorate.
This result provides continuous evidence that constrained accuracy is insensitive to diminishing off-mask discrimination.
The 24-node variant uses a context length of three and contains a strong destination-copy shortcut.
Its absolute infeasibility and accuracy should therefore not be compared directly with results on the complete network, and its graph-agnostic reference values differ accordingly.

\section{Autoregressive Rollouts and Decoding}
\label{app:rollouts}

\subsection{Protocol}

Rollouts use the first 1{,}000 test trajectories for which a directed path from the current node to the destination exists, leaving 984 Sioux Falls, 999 Jinan, and 996 Shenzhen cases.
Each rollout begins with the observed context and uses a step budget $\min(2d_{\mathrm{sp}}+10,100)$, where $d_{\mathrm{sp}}$ is the current shortest-path distance to the destination.
The principal analysis uses greedy argmax decoding.
A generated trajectory is feasible if every transition follows an edge, and it is a valid arrival if it reaches the destination while remaining feasible.
Route overlap compares the generated and observed edge sets using precision, recall, and F1.
For the camera-derived trajectories, skeleton F1 repeats the comparison only between consecutive camera-equipped nodes and is therefore unaffected by inter-camera interpolation.

\begin{table}[h]
\centering
\caption{Greedy autoregressive rollouts for the Transformer on 984 detailed Sioux Falls trajectories.
Each cell reports route-overlap F1, valid-arrival rate, and the fraction of trajectories that remain feasible throughout.}
\label{tab:rollouts}
\small
\begin{tabular}{lcc}
\toprule
Training objective & Constrained decoding & Unconstrained decoding \\
\midrule
Masked training & 0.68 / 70.7\% / 1.00 & 0.002 / 0.1\% / 0.001 \\
Full-vocabulary training & 0.59 / 56.6\% / 1.00 & 0.54 / 47.7\% / 0.52 \\
\bottomrule
\end{tabular}
\end{table}

For Jinan, the corresponding route-overlap F1 and valid-arrival pairs are 0.70/68.1\% and 0.004/0.3\% under masked training, and 0.61/57.3\% and 0.48/40.9\% under full-vocabulary training.
For Shenzhen, the corresponding pairs are 0.65/70.4\% and 0.003/0.0\% under masked training, and 0.60/64.1\% and 0.57/56.7\% under full-vocabulary training.
Skeleton F1 preserves the same ordering on both camera-derived networks.

\subsection{Search-based decoding}

For the full-vocabulary Sioux Falls model, sampling eight trajectories and selecting the highest-probability trajectory increases valid arrivals from the greedy 47.7\% to 57.6\%.
Beam search with width five increases the valid-arrival rate of the highest-scoring beam to 72.4\%.
This rate evaluates the beam selected by the model score rather than the best beam in hindsight.
The same search procedures also improve constrained models, so the result does not indicate that search intrinsically favors one training objective.
Rather, unconstrained search is effective only when the output distribution assigns meaningful probability to feasible continuations.
This observation reflects the general dependence of search-based decoding on the objective used to train the scores \cite{Wiseman2016Beam}.

\subsection{Road-closure stress test}

For each trajectory, the observed next edge is removed, and cases for which the destination becomes unreachable are excluded.
In the single-edge-ban condition, decoding is otherwise unconstrained and only the removed edge is suppressed when the trajectory is located at its source node.
In this condition the masked-trained model produces no valid arrivals on any network (0.0\% on Sioux Falls, Jinan, and Shenzhen), whereas the full-vocabulary model retains valid-rerouting rates of 5.0\%, 0.6\%, and 8.5\%.
When a complete and current mask reflecting the closure is instead supplied during constrained decoding, the masked-trained model reroutes better: valid-arrival rates of 24.8\%, 11.4\%, and 29.0\%, versus 17.3\%, 8.3\%, and 26.4\% for the full-vocabulary model, and 46.5\% on Sioux Falls under beam search of width five with the updated mask.
Because the removed edge renders the observed route infeasible by construction, route-overlap metrics are near zero for every model and valid arrival is the operative quantity.
Absolute rerouting rates remain low for both objectives, and these closure results are single-seed Transformer runs whose direction is consistent across the three networks.
The experiment therefore isolates dependence on the completeness and currency of the supplied constraint rather than general fragility.

\section{Data Audits and Reproducibility}
\label{app:audit}

Exact duplicate trajectories are frequent: on detailed Sioux Falls, 68.7\% of trajectories belong to a duplicate group and 80.1\% share an origin--destination pair with at least one other trajectory.
The camera-derived collections exhibit the same qualitative structure, measured on source data that is not redistributed with this paper.
Duplication on the simulated network is also consistent with the greater redundancy among long route sequences reported for simulated agents relative to observed travelers \cite{LaRock2026Simulated}.
A random 80/20 split therefore measures route prediction within the observed population rather than generalization to entirely novel routes.
Duplicate trajectories can inflate evaluation scores and are a recognized source of optimistic performance estimates \cite{Lee2022Deduplicating,Kapoor2023Leakage}.
This property affects absolute accuracy but not the comparison between objectives, because masked and full-vocabulary training use identical splits within each experiment.
A graph-blind first-order baseline that scores each out-neighbor by its training-split transition count reaches constrained accuracy 0.654 under a deterministic first-window evaluation convention ($n{=}19{,}089$; trained models are evaluated under the random-window convention of Appendix~\ref{app:data}), 19--28 points below the deep models' constrained accuracies (Table~\ref{tab:matrix}), so low-order transition statistics alone do not account for the reported accuracy.
The present experiments do not bound exact-duplicate sequence lookup, and a unique-route split is left for future work.
For the camera-derived networks, the intervening nodes between consecutive camera observations are reconstructed rather than observed.
We therefore report skeleton F1, which compares only camera-equipped nodes, alongside the full route overlap.
The metric preserves the principal rollout ordering and reduces the possibility that reconstruction alone explains the result.

The complete detailed Sioux Falls training-by-decoding grid was repeated over five independent seeds derived from \texttt{numpy.random.SeedSequence()}, each seed re-randomizing the model initialization, the 80/20 split, and the evaluation-window draw jointly; uncertainties below are sample standard deviations over the five seeds.
Across those seeds the Transformer attains constrained accuracy $0.931\pm0.005$ under masked training and $0.898\pm0.005$ under full-vocabulary training, with top-1 infeasibility $0.995\pm0.002$ and $0.031\pm0.004$ respectively.
The GAT attains constrained accuracy $0.934\pm0.004$ and $0.859\pm0.003$ with top-1 infeasibility $0.997\pm0.002$ and $0.068\pm0.004$, and the De~Bruijn model $0.920\pm0.002$ and $0.845\pm0.004$ with $0.992\pm0.001$ and $0.073\pm0.005$.
No standard deviation in the grid exceeds $0.011$, and the full-vocabulary-minus-masked gap in unconstrained accuracy exceeds $0.77$ in every one of the fifteen runs (per-architecture minima $0.852$, $0.796$, and $0.772$), at least seventy times the largest standard deviation.
The five seeds cover the Sioux Falls next-step training-by-decoding grid; the Jinan and Shenzhen grid rows and the rollout, closure, and diagnostic experiments use seed 42 only, and single-seed reporting does not characterize run-to-run variability in general \cite{Reimers2017Reporting,Henderson2018Matters}.
The per-epoch traces place masked-trained top-1 infeasibility at $0.985\pm0.003$ after the first epoch and $0.995\pm0.002$ after the fiftieth (five-seed means), so the effect is present from the start of training rather than emerging late.
Training and test losses remain closely aligned for both objectives, indicating that the contrast is not attributable to divergence or conventional overfitting.

\section{Relation to Prior Work}

Invalid-action masking guarantees feasible sampling and assigns zero policy-gradient contribution to excluded actions \cite{Huang2022Closer}.
Constrained training can also improve constrained decoding: for linear-chain conditional random fields constrained to a regular language specified by a fixed unambiguous automaton, the constrained estimator provably attains no worse constrained negative log-likelihood than the unconstrained one under the same parameterization \cite{Papay2022Constraining}.
That result concerns a different model class than the masked neural softmax studied here, but the constrained-accuracy results reported in Table~\ref{tab:matrix} point in the same direction.
The present question is different: whether evaluation under the same constraint characterizes the information identified across the complete output distribution.
The mechanism is also distinct from sampled-softmax bias \cite{Blanc2018Adaptive}, where stochastic candidate sampling admits correction and the bias decreases as additional negatives are included.
A feasibility mask is a deterministic restriction without a correction term, so excluded coordinates are structurally absent from the objective.
A concurrent preprint on constrained reinforcement learning jointly trains a feasibility classifier and policy so that deployment does not depend on an oracle mask \cite{Zabounidis2026Overcoming}.
It also identifies a converse failure mode in which unmasked training suppresses valid actions at unvisited states.
Hybrid conditional-choice and feasibility objectives therefore constitute a natural extension for graph-constrained path prediction.

A related line of work asks whether sequence models form coherent internal representations of the environment generating their training data \cite{Li2024Emergent}.
Most directly, \citet{Vafa2024Evaluating} find that models of taxi trajectories emit valid moves on 96--99\% of steps while the street map recovered from them is physically incoherent.
The present result provides an output-space counterpart and identifies a mechanism: when validity is supplied by an external mask rather than learned, a high validity rate does not by itself establish that the model represents the underlying structure because the objective never scores the excluded alternatives.
Consistently, the unconstrained baselines of \citet{Wu2017Modeling} attain next-road accuracy close to their constrained model, which aligns with the present finding that full-vocabulary training develops strong output-space feasibility discrimination.

Finally, the separation advocated in Section~\ref{sec:discussion}, namely estimating conditional choice in the objective while enforcing validity during decoding, is established practice in other domains.
Lexically constrained decoding imposes hard requirements at inference without altering the training objective \cite{Post2018Lexically}.
Similarly, shielding wraps a learned policy in an external mechanism that guarantees correctness properties the policy itself was not required to represent \cite{Alshiekh2018Shielding}.

\section*{GenAI Usage Statement}
Generative AI tools were used to assist with language editing of the manuscript, with refactoring and debugging of the experiment scripts, and with consistency checks between the reported numbers and the result files.
The research questions, experimental design, analyses, and conclusions are the authors' own, and the authors reviewed and verified all AI-assisted content.

\putbib[reference]
\end{bibunit}

\end{document}